\documentclass[10pt,twocolumn]{article}

\usepackage{amsmath,amssymb}
\usepackage{graphicx}
\usepackage{booktabs}
\usepackage{url}

\title{Where to Look: Gradient-Guided Visual Token Allocation in Vision-Language Models}
\author{
  Roy Abel \\
  Weizmann Institute of Science \\
  \and
  Shimon Ullman \\
  Weizmann Institute of Science \\
}
\date{} 

\begin{document}
\maketitle

\begin{abstract}
When the answer may use only $T$ visual tokens, a label-free gradient on a finer view that the answer never sees places those tokens better than uniform resize and better than relative attention.
The model answers from two images: a low-resolution view of the whole image ($T/2$ tokens) and one square crop ($T/2$).
The 1024-token view used to build the map is discarded.
Choice log-odds $|e \cdot \partial J/\partial e|$ and next-token entropy $\|\partial H/\partial e\|$ tie.
On held-out V* ($n=95$) with Qwen2.5-VL-7B, choice log-odds reaches 76.8\% at $T=256$, against 44.2\% for uniform resize and 63.2\% for relative attention on the same discarded view (21 items to 8, $p=0.024$).
The entropy gradient reaches 73.7\% and does not separate (6/9, $p=0.607$).
The same placement gap appears on the single-object questions of HR-Bench 8K.
On Qwen3-VL-8B, attention on the finer view stays at the uniform accuracy, and the gradient rises above it.
Both fine maps cost 53.3 analytic TFLOP at $T=256$, against 5.3 for uniform resize.
The method does not help when the image already fits in $T$, and on POPE at $T=1024$ every crop, including a random crop and a center crop, drops about four points.
\end{abstract}

\section{Introduction}

A fixed visual encoding cannot recover a detail it has already dropped, so a token budget has to be spent by choosing a region to encode again.
Abel and Ullman describe a task-dependent top-down signal that travels on the same stream as the learning signal and chooses where high-resolution processing is spent, on top of a coarse view \cite{abel2024}.
We use only that allocation pattern.
The analogy that matches the results is foveation: high-resolution processing on a small instructed region, and a coarse view of the rest.
Biology is not a contribution of this paper, and neither is feature gating.

The claim is about a fixed answer-token budget.
When the answer may use only $T$ visual tokens, a label-free gradient on a finer view that the answer never sees places those tokens better than uniform resize and better than relative attention.
The model answers from two images.
One is the whole image resized to $T/2$ visual tokens.
The other is one square crop, also encoded at $T/2$.
Two scalars are read on the visual tokens at the input of the language model.
Choice log-odds scores a token by $|e \cdot \partial J/\partial e|$, where $J$ is the log-odds of the choice the model currently ranks first.
Next-token entropy scores a token by $\|\partial H/\partial e\|$.
The tables use choice log-odds.
The entropy score is the control, and the two tie.
The 1024-token view used to build a fine map is discarded after the map is read.
Nothing is masked in feature space.
The gradient is a localizer for the token budget.
It is computed at inference, as Grad-CAM and other saliency methods already do \cite{selvaraju2017gradcam}, and it is not a statement of which answer is correct.

On the held-out half of V* ($n=95$), Qwen2.5-VL-7B with the fine choice-log-odds gradient reaches 76.8\% at $T=256$.
Uniform resize reaches 44.2\%.
Relative attention, given the same 1024-token view and the same answer budget, reaches 63.2\% (21 items solved by the gradient and missed by attention, 8 the other way, $p=0.024$).
The fine entropy gradient reaches 73.7\%.
Its paired test against choice log-odds is 6/9 ($p=0.607$): entropy is correct and log-odds is wrong on 6 of the disagreements, and log-odds is correct on 9.
The choice-log-odds run scores 76.8\%, which is above uniform resize at $T=1024$ (68.4\%) and at $T=2048$ (72.6\%).
Most items tie across those budgets.
A paired sign test on the saved predictions is 13/5 ($p=0.096$) against uniform resize at $T=1024$ and 13/9 ($p=0.523$) against uniform resize at $T=2048$, so the accuracy is higher and the paired test is not a significant win.
Section~\ref{sec:flops} records the cost: both fine maps spend 53.3 analytic TFLOP at $T=256$.
This paper does not claim a FLOP saving.

The rest of the paper checks the same comparison on other Qwen-VL checkpoints and on HR-Bench, including fine relative attention on HR-Bench 8K and on Qwen3-VL-8B, states the settings where the crop does not help, and accounts for the FLOPs.
We write \emph{fine gradient} for choice log-odds on the discarded 1024-token view (the run labeled \texttt{v1024}), \emph{fine entropy gradient} for the entropy score on that view (\texttt{ev1024}), \emph{coarse gradient} for choice log-odds on the $T/2$ view (\texttt{td\_emb}), \emph{fine relative attention} for relative attention on the discarded 1024-token view (\texttt{rv1024}), and \emph{coarse relative attention} for relative attention on the $T/2$ view (\texttt{relatt}).

\section{Related work}

\paragraph{Entropy-gradient crops.}
Gr{\"o}pl, Jung, Kim, Pollefeys, and Hong backpropagate the Shannon entropy of the next-token distribution to the projected visual embeddings and score each token by $\|\partial H/\partial v\|$ \cite{gropl2026egg}.
Crops are added on top of the default-resolution image, and the procedure iterates.
On Qwen2.5-VL-7B their Table 1 reports V* at 73.30 for the base model and 86.91 with their method.
That figure is a different protocol from the held-out $n=95$ result at $T=256$ in this paper.
Their LLaVA-1.6 ablation scores entropy at 73.30 and the log of the top-1 probability at 73.29 on V*.
Under the budget here the two scalars likewise tie: the entropy gradient reaches 73.7\% at $T=256$ and choice log-odds reaches 76.8\% (6/9, $p=0.607$).
The comparison in this paper holds the answer at $T$, spends that budget on one low-resolution whole image and one square, and discards the 1024-token view.

\paragraph{Relative-attention crops.}
Zhang, Khayatkhoei, Chhikara, and Ilievski crop a region from a relevance map and concatenate the crop with the original image \cite{zhang2025vicrop}.
Their relative-attention map divides last-token attention to the image by the same attention under a generic prompt.
They also define a gradient-weighted attention map, and pure-grad, the $\ell_2$ norm of an input-pixel gradient of the log of the top-1 probability.
On LLaVA-1.5 their Table 2 reports V* at 42.41 with no crop, 62.30 with relative attention, and 46.07 with pure-grad.
Those three numbers are LLaVA-1.5 under their window rule.
The comparison in this paper is an equal answer-token count on Qwen, and, for attention, the same discarded 1024-token view.

\paragraph{Other zoom procedures.}
Liu, Hu, Zou, Wu, Xu, and Zheng re-evaluate ViCrop and report a V* average of 82.2 on Qwen2.5-VL-7B at the model's native resolution, on 191 samples \cite{liu2025hide}.
That is a native-resolution number on a different sample.
The fixed-budget attention control in this paper is the discarded 1024-token view on the held-out 95 questions.
Shen, Zhao, Zhao, Xu, Zhang, Zhu, and Yin run a training-free tree search over zoomed regions, with no gradient and no fixed token budget \cite{shen2025zoomeye}.

\paragraph{Guided visual search.}
Wu and Xie use an instructed search procedure, with a separate search model, to find small evidence in a high-resolution image, and they release V* as the benchmark for that skill \cite{wu2024vstar}.
We evaluate on their held-out questions.
We do not train a search policy.
The localizer is one backward pass of the model that will answer.

\paragraph{High-resolution encodings.}
Qwen2.5-VL encodes images at a native dynamic resolution \cite{qwen2025vl}.
LLaVA-UHD slices a native-resolution image into variable-sized tiles before the encoder \cite{guo2024llavauhd}.
InternVL likewise divides an image into tiles that are encoded and then passed to the language model \cite{chen2024internvl}.
Those methods change how many tokens the whole image receives.
Here the answer budget $T$ is fixed, and the backward pass only chooses which region is encoded a second time.

\paragraph{Token pruning.}
FastV drops visual tokens inside later layers of the language model \cite{chen2024fastv}.
VisionZip keeps a subset of encoder tokens and merges the rest \cite{yang2025visionzip}.
Pruning a token the encoder has already produced is a different operation from choosing a region to encode again.
A fixed encoding cannot recover a detail it never resolved.

\paragraph{Gradients at inference.}
Grad-CAM reads class gradients at inference to explain a convolutional network \cite{selvaraju2017gradcam}.
Chefer, Gur, and Wolf propagate relevance through transformer attention \cite{chefer2021}.
The gradient in this paper is not offered as an explanation, and it does not say which option is correct.
$J$ is the log-odds of the option the model currently prefers.
The new piece is the budgeted re-encode: the map selects one square, that square is encoded at $T/2$, and the high-resolution view that produced a fine map is not part of the answer.

\section{Method}
\label{sec:method}

The answer always consumes at most $T$ visual tokens, split evenly between a global view and one crop.
On Qwen2.5-VL the token side is 28 pixels and the grid keeps the image aspect within 10\%.
On Qwen3-VL the token side is 32 pixels.
Realized counts sit slightly under the budget: at $T=256$ the two-image answers use 242 visual tokens and uniform resize uses 248.
Five steps produce the answer.

\begin{enumerate}
\item \textbf{Resize to $T/2$.}
The whole image is resized to a grid of at most $T/2$ visual tokens.
This is the global view the answer will see.

\item \textbf{Optional discarded 1024-token view.}
Coarse gradient and coarse relative attention compute their map on that global view.
Fine gradient and fine relative attention resize the same image to 1024 visual tokens, compute the map there, and discard the view.
The answer never receives those tokens.

\item \textbf{Backward pass of one scalar.}
Let $e$ be the visual-token embeddings at the input of the language model, after the merger.
Backpropagation stops at the detached merger output, so the vision encoder is not in the graph.
Choice log-odds sets $J$ to the top-choice logit minus the log-sum-exp of the other choice logits, and scores a token by $|e \cdot \partial J/\partial e|$, summed over channels.
Next-token entropy sets $H$ to the Shannon entropy of the next-token distribution, and scores a token by $\|\partial H/\partial e\|$.
The runs in the main tables use choice log-odds.
The entropy score is the control, reported as the fine entropy gradient, and it is computed on the discarded 1024-token view.
The fine gradient uses choice log-odds on that same discarded view.
The coarse gradient uses choice log-odds on the $T/2$ view.

\item \textbf{One highest-mass square.}
The map is bilinearly upsampled to the original image.
One square window of highest total mass is kept.
Its side is the side that the crop's token share, $T/2$, covers at the native token size, clipped to the image.

\item \textbf{Re-encode and answer.}
The crop is cut from the original image and resized to $T/2$ tokens.
The model answers from two images in order: the global view, then the crop.
Nothing is masked, gated, or replaced in feature space.
Both images are ordinary forwards.
\end{enumerate}

Relative attention, used only as a comparison, follows the ViCrop ratio \cite{zhang2025vicrop}.
At one language-model layer, attention from the last token onto the image tokens is averaged over heads and divided by the same quantity under a fixed generic prompt.
On Qwen2.5-VL-7B that layer is layer 22 of 28, and the map forward stops after it, so 23 layers run.
On Qwen2.5-VL-3B the layer is 28 of 36.
On Qwen3-VL-2B it is layer 22 of 28, and on Qwen3-VL-8B it is layer 28 of 36.
The fine and coarse attention variants differ only in which view is used to build the map.
The answer budget and the one-square rule are the same as for the gradient.

Uniform resize is the whole image resized to at most $T$ tokens, with no crop and no map.

\section{Experiments}

\subsection{Setup}

The main model is Qwen2.5-VL-7B-Instruct.
V* held-out is the 95 questions after the 96 used to choose the 1024-token map view.
All numbers below are from that held-out split, or from the other held-out files named in the text.
HR-Bench has single-object and cross-object questions \cite{wang2024hrbench}.
The 4K file is cycles 0 and 1, 400 items; question-level tests group items by $\mathrm{id}/\!/4$, and those are the tests we quote.
The 8K file is cycle 0 only, 200 questions, one option order.
That sign test is already question-level; we do not group it by four.
Accuracy is the fraction of items whose selected option matches the label.
Every $p$-value is a paired two-sided exact binomial test on the items where the two methods disagree.
Counts are written as wins/losses for the method named first.

\subsection{Held-out V*}
\label{sec:vstar}

Table~\ref{tab:vstar} is the main result.
At $T=256$ the fine gradient reaches 76.8\%, uniform resize 44.2\% (37/6, $p<0.001$), coarse relative attention 52.6\% (21/13, $p=0.229$), coarse gradient 56.8\% (21/9, $p=0.043$), and fine relative attention 63.2\% (24/6 against uniform resize, $p=0.0014$).
The fine entropy gradient reaches 73.7\% (33/5 against uniform resize, $p=0.000004$; 24/8 against the coarse gradient, $p=0.007$).
At $T=576$ the fine gradient reaches 80.0\% against uniform resize at 58.9\% (25/5, $p<0.001$).
Coarse gradient is 71.6\% (20/8, $p=0.036$).
Coarse relative attention is 63.2\% (15/11, $p=0.557$) and fine relative attention is 67.4\% (16/8, $p=0.152$).
The fine entropy gradient is 76.8\% (22/5 against uniform resize, $p=0.001514$; 15/10 against the coarse gradient, $p=0.424$).
Against the fine gradient the entropy paired test is 6/9 at both budgets ($p=0.607$).
In that line the first count is the entropy gradient correct and choice log-odds wrong.

\begin{table*}[t]
\centering
\caption{Held-out V*, Qwen2.5-VL-7B, $n=95$. Accuracy (\%) at answer-token budget $T$. Fine relative attention and the fine entropy gradient were run at $T=256$ and $T=576$ only. At $T=2048$ the fine gradient and the coarse gradient are the same run: the global half of the answer is already a 1024-token view.}
\label{tab:vstar}
\begin{tabular}{lcccc}
\toprule
Method & $T=256$ & $T=576$ & $T=1024$ & $T=2048$ \\
\midrule
Uniform resize & 44.2 & 58.9 & 68.4 & 72.6 \\
Coarse relative attention & 52.6 & 63.2 & 70.5 & 80.0 \\
Coarse gradient & 56.8 & 71.6 & 78.9 & 77.9 \\
Fine relative attention & 63.2 & 67.4 & -- & -- \\
Fine entropy gradient & 73.7 & 76.8 & -- & -- \\
Fine gradient & 76.8 & 80.0 & 77.9 & 77.9 \\
\bottomrule
\end{tabular}
\end{table*}

\begin{table}[t]
\centering
\caption{Paired exact tests on held-out V*, $n=95$. Counts are wins/losses for the first method. The fine-gradient row against fine relative attention is the complement of the \texttt{rv1024} versus \texttt{v1024} line in \texttt{p2\_vstar\_heldout\_rv1024/summary.txt} (8/21 and 7/19). The fine-entropy rows copy \texttt{p2\_vstar\_heldout\_ev1024/summary.txt}, where the first count is entropy correct.}
\label{tab:sign}
\small
\begin{tabular}{lcc}
\toprule
Comparison & $T=256$ & $T=576$ \\
\midrule
Coarse rel.\ att.\ vs uniform & 21/13, .229 & 15/11, .557 \\
Coarse gradient vs uniform & 21/9, .043 & 20/8, .036 \\
Fine rel.\ att.\ vs uniform & 24/6, .0014 & 16/8, .152 \\
Fine gradient vs uniform & 37/6, $<$.001 & 25/5, $<$.001 \\
Fine gradient vs fine rel.\ att. & 21/8, .024 & 19/7, .029 \\
Fine entropy vs uniform & 33/5, .000004 & 22/5, .001514 \\
Fine entropy vs coarse grad. & 24/8, .007 & 15/10, .424 \\
Fine entropy vs fine gradient & 6/9, .607 & 6/9, .607 \\
\bottomrule
\end{tabular}
\end{table}

The matched-attention comparison is the fine-gradient row of Table~\ref{tab:sign}.
Once both methods see the 1024-token view, choice log-odds still places the crop better than attention: 76.8\% against 63.2\% at $T=256$ (21/8, $p=0.024$) and 80.0\% against 67.4\% at $T=576$ (19/7, $p=0.029$).
In \texttt{p2\_vstar\_heldout\_rv1024/summary.txt} that line is \texttt{rv1024} versus \texttt{v1024}, 8/21 and 7/19, so the gradient is ahead 21 to 8 and 19 to 7.
Giving attention the finer view moves it from 52.6\% to 63.2\% at $T=256$ (18/8, $p=0.076$) and does not produce a significant change at $T=576$ (13/9, $p=0.523$).
The entropy gradient ties choice log-odds on this split, so the gap against attention is carried by using a gradient on the discarded view.
The entropy run was not paired with fine attention in either summary.

\begin{figure*}[t]
\centering
\includegraphics[width=\textwidth]{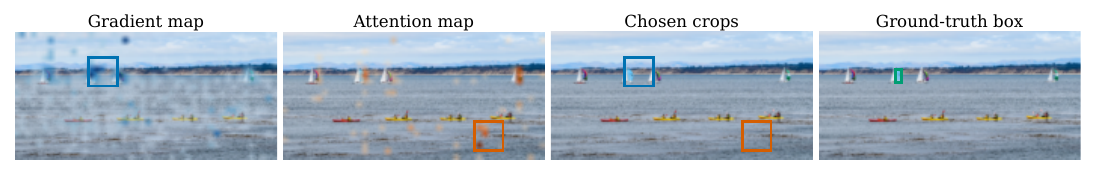}
\caption{Held-out V* item 21, Qwen2.5-VL-7B, $T=256$.
Left to right: the fine gradient map, the fine relative-attention map, the crops those maps chose, and the ground-truth box.
Blue is the fine-gradient crop and orange is the fine-attention crop.
The gradient crop contains the ground-truth center; the attention crop does not.
Both maps are the discarded 1024-token views.}
\label{fig:qual}
\end{figure*}

The gain is carried by direct-attribute questions.
At $T=256$ there are 55 of those and 40 relative-position questions.
Fine gradient scores 85.5\% on direct attributes against 38.2\% for uniform resize, and 65.0\% on relative position against 52.5\%.
Fine relative attention scores 69.1\% and 55.0\% on the same split.
Crop placement agrees with that split.
At $T=256$, crop\_hit, the share of ground-truth centers inside the crop, is 0.184 for coarse relative attention, 0.326 for the coarse gradient, 0.474 for fine relative attention, 0.632 for the fine entropy gradient, and 0.779 for the fine gradient.
At $T=576$ the same five numbers are 0.405, 0.658, 0.474, 0.689, and 0.847.
At $T=256$ the fine entropy gradient scores 78.2\% on direct attributes and 67.5\% on relative position.
Fine attention's hit rate does not rise between these two budgets.
The fine gradient's does, because the crop tokens increase while its map stays the 1024-token view.
Figure~\ref{fig:qual} is one item from that comparison at $T=256$.

\begin{figure*}[t]
\centering
\includegraphics[width=\textwidth]{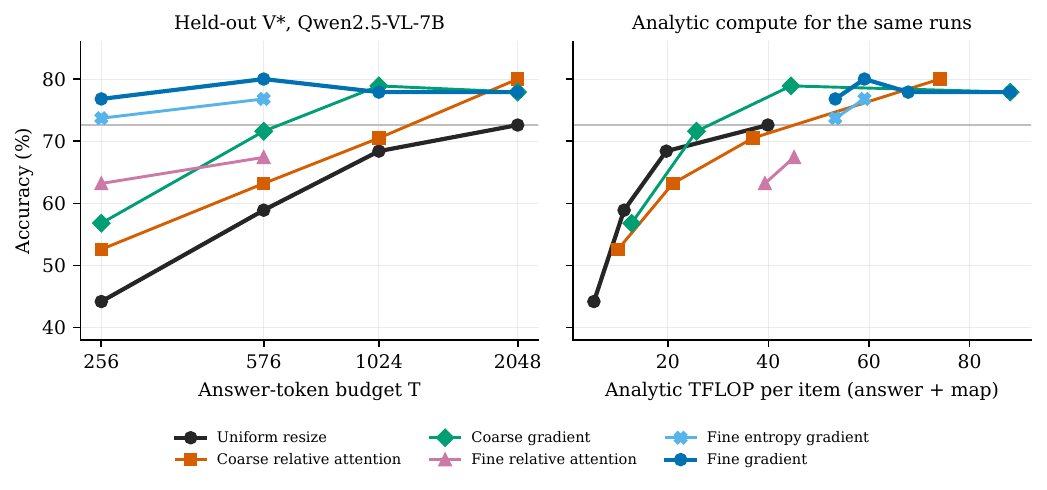}
\caption{Held-out V*, Qwen2.5-VL-7B, $n=95$.
Left: accuracy against the answer-token budget.
Right: the same runs against analytic TFLOP per item, counting the answer forward and the map.
The horizontal line is uniform resize at $T=2048$ (72.6\%).
Fine relative attention and the fine entropy gradient were measured only at $T=256$ and $T=576$.
Those two fine gradients share an analytic cost, so their right-hand markers sit on the same TFLOP: 53.3 at $T=256$ and 59.1 at $T=576$.
The right-hand panel is a cost axis.
At $T=256$ those fine gradients are the expensive points, at 53.3 TFLOP, against 5.3 for uniform resize.}
\label{fig:main}
\end{figure*}

At $T=1024$ the fine gradient is 77.9\% (14/5 against uniform resize, $p=0.064$) and the coarse gradient is 78.9\% (17/7, $p=0.064$).
At $T=2048$ the two gradient runs coincide at 77.9\%, against uniform resize at 72.6\% (12/7, $p=0.359$).
The extra view has nothing left to add once the answer's own global half is already 1024 tokens.
The fine entropy gradient was not run at $T=1024$ or $T=2048$.
Figure~\ref{fig:main} plots the six curves against the budget and against analytic TFLOP.

\subsection{Other models}

Table~\ref{tab:models} repeats the held-out 95 questions on three further checkpoints, at $T=256$ and $T=576$ only.

\begin{table}[t]
\centering
\caption{Held-out V*, $n=95$, accuracy (\%) of uniform resize and the fine gradient. $p$ is the paired test of the fine gradient against uniform resize.}
\label{tab:models}
\small
\begin{tabular}{lccc}
\toprule
Model & Uniform & Fine grad. & $p$ \\
\midrule
Qwen2.5-VL-3B & 55.8 / 62.1 & 73.7 / 73.7 & .001 / .061 \\
Qwen3-VL-2B & 51.6 / 63.2 & 63.2 / 70.5 & .108 / .265 \\
Qwen3-VL-8B & 57.9 / 70.5 & 75.8 / 80.0 & .006 / .093 \\
\bottomrule
\end{tabular}
\end{table}

On Qwen2.5-VL-3B the fine gradient is 73.7\% at both budgets, against 55.8\% and 62.1\%.
The paired test is significant at $T=256$ (21/4, $p=0.001$) and not at $T=576$ (20/9, $p=0.061$).
On Qwen3-VL-8B the fine gradient matches the 7B level, 75.8\% and 80.0\%, against a higher uniform baseline (57.9\% and 70.5\%).
The test is significant at $T=256$ (26/9, $p=0.006$) and not at $T=576$ (16/7, $p=0.093$).
It does beat coarse relative attention at both budgets (23/4, $p<0.001$, and 20/5, $p=0.004$).
Coarse gradient on this 8B checkpoint does not beat uniform resize (54.7\%, 18/21, $p=0.749$ at $T=256$; 74.7\%, 12/8, $p=0.503$ at $T=576$).
On Qwen3-VL-2B the fine gradient is again the best row, 63.2\% and 70.5\% against 51.6\% and 63.2\%, and it beats coarse relative attention at $T=256$ (26/7, $p=0.001$).
The gain over uniform resize is the same direction and is not significant ($p=0.108$ and $p=0.265$).
At $T=256$ the fine crop contains the ground-truth center on 0.605 of 2B items and 0.684 of 8B items, against 0.779 on the 7B model.
Direct-attribute questions carry the 8B gain: 76.4\% against 49.1\% for uniform resize at $T=256$, while relative position is 75.0\% against 70.0\%.

Table~\ref{tab:qwen3} adds fine relative attention on this checkpoint, at layer 28 of 36, on the discarded 1024-token view.
At $T=256$ that map scores 57.9\%, tied with uniform resize (16/16, $p=1$), while coarse relative attention is 55.8\% and the fine gradient is 75.8\%.
The summary line is \texttt{rv1024} versus \texttt{v1024}, 5/22 ($p=0.001514$): fine attention is correct and the gradient is wrong on 5 disagreements, and the gradient is correct on 22.
At $T=576$ fine attention is 68.4\% against uniform resize at 70.5\% (10/12, $p=0.832$) and against the fine gradient at 80.0\% (7/18, $p=0.043285$), with the gradient ahead on the second count.
At $T=256$, crop\_hit is 0.484 for fine attention and 0.684 for the fine gradient.
On this model the finer view leaves attention at uniform resize, and the gradient moves the accuracy.

\begin{table}[t]
\centering
\caption{Qwen3-VL-8B, held-out V*, $n=95$. Accuracy (\%). Fine relative attention is layer 28 of 36 on the discarded 1024-token view.}
\label{tab:qwen3}
\small
\begin{tabular}{lcc}
\toprule
Method & $T=256$ & $T=576$ \\
\midrule
Uniform resize & 57.9 & 70.5 \\
Coarse relative attention & 55.8 & 64.2 \\
Fine relative attention & 57.9 & 68.4 \\
Fine gradient & 75.8 & 80.0 \\
\bottomrule
\end{tabular}
\end{table}

Figure~\ref{fig:repl} shows the 8B points next to HR-Bench 8K.

\subsection{HR-Bench}

On HR-Bench 4K, cycles 0--1 (400 items), the fine gradient beats uniform resize at every budget on the question-level test.
The accuracies are 66.2\%, 71.2\%, 70.5\%, and 73.2\%, against 50.5\%, 54.5\%, 60.2\%, and 63.5\%.
The question-level counts are 62/22, 59/16, 43/18, and 44/17, with $p<0.001$, $p<0.001$, $p=0.002$, and $p=0.001$.
At $T=2048$ the fine gradient is identical to the coarse gradient (73.2\%).
Single-object questions carry the gain.
At $T=256$ the fine gradient scores 83.0\% on single-object questions and 49.5\% on cross-object questions, against 50.0\% and 51.0\% for uniform resize.
At $T=576$ the split is 82.5\% and 60.0\%, against 58.0\% and 51.0\%.
The coarse gradient at $T=256$ is 51.7\% overall (question-level 38/35, $p=0.815$).

On HR-Bench 8K, cycle 0 (200 questions), the fine gradient is 61.0\% at $T=256$ and 60.5\% at $T=576$, against uniform resize at 37.0\% and 42.5\% (64/16 and 52/16, both $p<0.001$).
The coarse gradient is 32.5\% at $T=256$ (18/27, $p=0.233$) and 49.5\% at $T=576$ (29/15, $p=0.049$).
Single-object questions carry the fine-gradient gain: 77.0\% against 35.0\% at $T=256$, and 75.0\% against 43.0\% at $T=576$.
Cross-object questions do not.
They score 45.0\% against 39.0\% (17/11, $p=0.34$) and 46.0\% against 42.0\% (16/12, $p=0.57$).

Fine relative attention on the same 200 questions, with items left ungrouped, scores 48.0\% at $T=256$ and 49.0\% at $T=576$ (Table~\ref{tab:hr8k}).
The parenthetical counts are cross-object, then single-object.
On single-object questions the summary line \texttt{rv1024} versus \texttt{v1024} is 6/29 at $T=256$ ($p=0.000117$) and 5/22 at $T=576$ ($p=0.001514$).
The first count is fine attention correct and the gradient wrong.
Fine attention still beats uniform resize on those single-object questions at $T=256$ (25/6, $p=0.000878$).
Cross-object questions do not separate fine attention from the fine gradient (8/11, $p=0.648$ at $T=256$; 7/13, $p=0.263$ at $T=576$).
At $T=256$ the analytic cost is 39.8 TFLOP for fine attention and 54.2 for the fine gradient.

\begin{table}[t]
\centering
\caption{HR-Bench 8K, cycle 0, 200 questions, Qwen2.5-VL-7B. Accuracy (\%) written as all (cross/single). Items are not grouped by four.}
\label{tab:hr8k}
\small
\begin{tabular}{lcc}
\toprule
Method & $T=256$ & $T=576$ \\
\midrule
Uniform resize & 37.0 (39.0/35.0) & 42.5 (42.0/43.0) \\
Fine relative attention & 48.0 (42.0/54.0) & 49.0 (40.0/58.0) \\
Fine gradient & 61.0 (45.0/77.0) & 60.5 (46.0/75.0) \\
\bottomrule
\end{tabular}
\end{table}

\begin{figure*}[t]
\centering
\includegraphics[width=\textwidth]{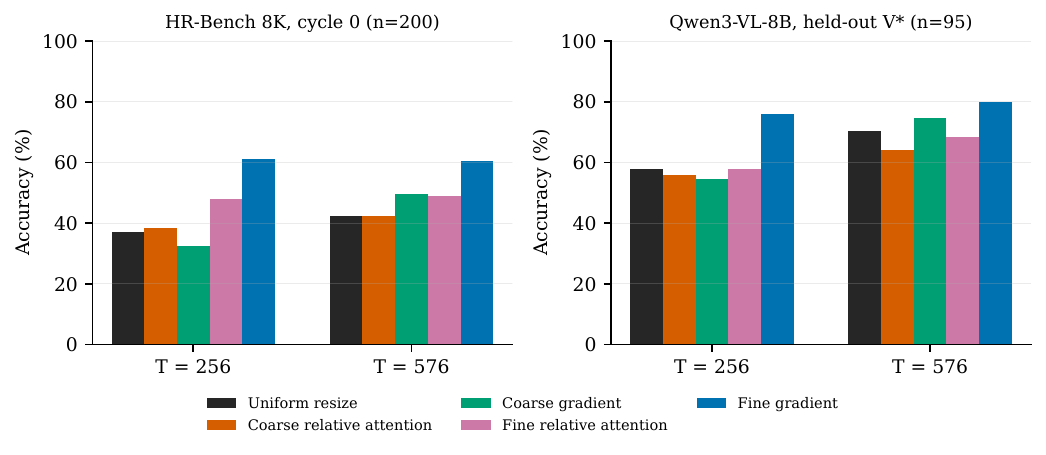}
\caption{Left: HR-Bench 8K, cycle 0, 200 questions, one option order.
Right: Qwen3-VL-8B on held-out V*, $n=95$.
Both panels are accuracy at $T=256$ and $T=576$.
Fine relative attention is the discarded 1024-token view.
The fine entropy gradient is in Figure~\ref{fig:main}; it was run on held-out V* with Qwen2.5-VL-7B.}
\label{fig:repl}
\end{figure*}

Figure~\ref{fig:repl} plots both budgets.

\subsection{Where the crop does not help}


The method does not help when the image already fits in $T$.
On TextVQA held-out ($n=500$) the coarse gradient scores 77.3\% at $T=256$ against 77.1\% for uniform resize (52/50, $p=0.921$).
The same comparison at $T=576$, $1024$, and $2048$ has $p=0.512$, $0.207$, and $0.883$.
No map in that file is a significant change from uniform resize.

On POPE held-out ($n=300$) at $T=1024$, uniform resize scores 89.3\%.
A crop drops the score by about four points for every placement rule: coarse gradient 85.0\% (1/14, $p=0.001$), coarse relative attention 84.7\% (1/15, $p=0.001$), a random crop 85.0\% (2/15, $p=0.002$), and a center crop 85.3\% (2/14, $p=0.004$).
The drop is the budget split.
Half of the tokens leave the global view, and a zoom does not pay for that split on POPE.
The gains that do appear are carried by direct-attribute questions on V* and by single-object questions on HR-Bench.
Cross-object questions on HR-Bench 8K are not a significant change from uniform resize.

\subsection{FLOP accounting}
\label{sec:flops}

\begin{table}[t]
\centering
\caption{Analytic TFLOP per item on held-out V*, Qwen2.5-VL-7B, answer forward plus map. One decimal place, as printed in \texttt{summary.txt}. The fine entropy gradient matches the fine gradient: both maps are one full language-model forward and one full language-model backward on the same 1024-token view.}
\label{tab:flops}
\small
\begin{tabular}{lcc}
\toprule
Method & $T=256$ & $T=576$ \\
\midrule
Uniform resize & 5.3 & 11.3 \\
Coarse relative attention & 10.1 & 21.0 \\
Coarse gradient & 12.8 & 25.7 \\
Fine relative attention & 39.3 & 45.1 \\
Fine entropy gradient & 53.3 & 59.1 \\
Fine gradient & 53.3 & 59.1 \\
\bottomrule
\end{tabular}
\end{table}

Table~\ref{tab:flops} is the cost of the curves in Figure~\ref{fig:main}.
At $T=256$ the fine gradient and the fine entropy gradient each spend 53.3 TFLOP, and uniform resize spends 5.3.
Uniform resize at $T=2048$ spends 39.9 TFLOP to reach 72.6\%.
The fine gradient at $T=256$ spends more compute than that and scores 76.8\%.
We do not describe this as a saving.

The answer forward is identical for the fine gradient and fine relative attention.
At $T=256$ its mean over the 95 items is 5.204 TFLOP.
The 13.990 TFLOP gap between their totals is entirely the map.
The gradient forward finishes the last 5 language-model layers, which the attention map does not run (2.536 TFLOP), and backpropagates choice log-odds through all 28 layers to the visual-token embeddings (28.407 TFLOP).
That backward term is charged as twice a full language-model forward.
The vision encoder is not in the graph.
Attention instead pays a second vision forward (5.486 TFLOP) and a 23-layer forward of the generic prompt (11.467 TFLOP).
The runtime cache skips the second encode.
The analytic count still includes it.
The four terms reconstruct the stored gap:
$(2.536 + 28.407) - (5.486 + 11.467) = 13.990$.
On HR-Bench the fine map is the same kind of cost: 54.5 TFLOP against 5.6 for uniform resize on 4K at $T=256$, and 54.2 against 5.5 on 8K at $T=256$.
Fine attention on that 8K file costs 39.8 TFLOP at $T=256$.

\section{Limitations}

The fine map is a large compute item, about 53 TFLOP at $T=256$ on the 7B model, and the paper's claim is about placement of a token budget rather than about FLOPs.
Choice log-odds and next-token entropy tie on held-out V* (6/9, $p=0.607$ at both budgets).
That entropy comparison is the Qwen2.5-VL-7B file only.
The gradient localizes the model's current top choice.
A confident wrong answer can spend the crop on the evidence for that wrong answer.
One square is the whole high-resolution budget.
Questions that need two regions sit outside the method as tested.
On held-out V* the gain is larger for direct attributes than for relative position (Section~\ref{sec:vstar}), and on HR-Bench 8K the cross-object comparison with uniform resize is not significant.
Cross-object fine attention also does not separate from the fine gradient (8/11, $p=0.648$ at $T=256$; 7/13, $p=0.263$ at $T=576$).
Qwen3-VL-2B moves in the same direction and does not significantly beat uniform resize.
On the 8B model the $T=576$ comparison of the fine gradient with uniform resize has $p=0.093$, and fine attention at $T=256$ ties uniform resize (16/16, $p=1$).
At $T=2048$ on held-out V* the fine gradient collapses to the coarse gradient, and neither paired test against uniform resize is significant.
TextVQA and the POPE budget-split result are the cases where a second encoding is the wrong use of $T$.
The allocator is implemented for Qwen2.5-VL and Qwen3-VL.

\section{Conclusion}

When the answer may use only $T$ visual tokens, a label-free gradient on a finer view that the answer never sees places that budget better than uniform resize and better than relative attention.
The model answers from a low-resolution whole image and one square crop, and the 1024-token view is discarded.
On held-out V* with Qwen2.5-VL-7B, choice log-odds reaches 76.8\% at 256 answer tokens, against 44.2\% for uniform resize and 63.2\% for relative attention on the same discarded view.
The entropy gradient reaches 73.7\% and the paired test is 6/9 ($p=0.607$).
On Qwen3-VL-8B, attention on the finer view stays at the uniform accuracy and the gradient rises above it.
On HR-Bench 8K the single-object questions show the same gap.
The map is expensive, the gradient is not a certificate of the correct answer, and the crop does not help when the image already fits in the budget or when the question is not about one region.

\bibliographystyle{plain}
\bibliography{refs}

\end{document}